%% file: main.tex
\documentclass[10pt,twocolumn,letterpaper]{article}
\usepackage[T1]{fontenc}
\PassOptionsToPackage{table}{xcolor}
\usepackage[pagenumbers]{cvpr}

\input{preamble}

\definecolor{cvprblue}{rgb}{0.21,0.49,0.74}
\usepackage[pagebackref,breaklinks,colorlinks,allcolors=cvprblue]{hyperref}
\title{Seg-RSI: Harness--Tool Co-Evolution for Reasoning Segmentation}
\author{%
Xingyu Qian$^{1}$, Jiayang Xu$^{1}$, Yuelin Zhang$^{1}$, Songyou Li$^{1}$,\\
Yufei Li$^{1}$, Jiacheng Cen$^{1}$, Dan Shen$^{2}$, Wenbing Huang$^{1}$\\[3pt]
$^{1}$Renmin University of China\\
$^{2}$Chinese People's Liberation Army General Hospital
}
\begin{document}
\maketitle
\input{00_abstract}
\input{01_introduction}
\input{02_related_work}
\input{03_method}
\input{04_experiments}
\input{06_conclusion}
\input{07_llm_usage}

{\small
\bibliographystyle{ieeenat_fullname}
\bibliography{references}
}
\clearpage
\hypersetup{pageanchor=false}
\backrefsetup{disable}

\maketitlesupplementary
\appendix
\input{05_appendix}
\end{document}

%% file: preamble.tex

\usepackage{tabularx}
\usepackage{multirow}
\newcolumntype{Y}{>{\centering\arraybackslash}X}
\definecolor{SegFinalBlue}{RGB}{232,242,252}
\definecolor{SegGainGreen}{RGB}{28,118,65}
\definecolor{SegLossRed}{RGB}{180,40,40}

\newcommand{\SegScore}[1]{\mbox{\makebox[19pt][r]{#1}\hspace{21pt}}}
\newcommand{\SegUp}[2]{\makebox[19pt][r]{#1}\makebox[21pt][l]{\hspace{1pt}{\scriptsize\bfseries\textcolor{SegGainGreen}{(+#2)}}}}

%% file: 00_abstract.tex
\begin{abstract}
Agentic reasoning segmentation enables vision-language models (VLMs) to interact with segmentation tools through spatial prompts and iterative feedback. In such systems, segmentation failures can arise at multiple stages, including target localization, prompt generation, mask prediction, and candidate selection. However, existing approaches often optimize agent tool-use strategies or segmentation models in isolation, overlooking how changes in one component affect the other. The agent determines the prompts received by the tool, while the tool's outputs influence the agent's subsequent decisions. We propose \textbf{Seg-RSI}, a recursive Harness-Tool Co-Evolution framework that jointly improves an executable agent harness and a trainable segmentation tool while keeping the underlying VLM frozen. Specifically, \textbf{Experience-Guided Harness Evolution} diagnoses interaction failures from execution trajectories and revises the executable harness to improve the agent's tool-use behavior, while \textbf{Agent-Conditioned Tool Evolution} optimizes the segmentation tool using prompts generated by the evolved agent and ground-truth supervision. The updated system then generates new execution experience to guide the next round of evolution. Evolved on ReasonSeg, Seg-RSI achieves average gains of \textbf{4.77 percentage points in cIoU} and \textbf{2.19 in gIoU} across four reasoning segmentation benchmarks, improving both metrics on all four. Further evaluations show promising generalization to medical out-of-distribution benchmarks.
\end{abstract}

%% file: 01_introduction.tex
\section{Introduction}
\label{sec:intro}

\begin{figure*}[t]
\centering
\includegraphics[width=\textwidth]{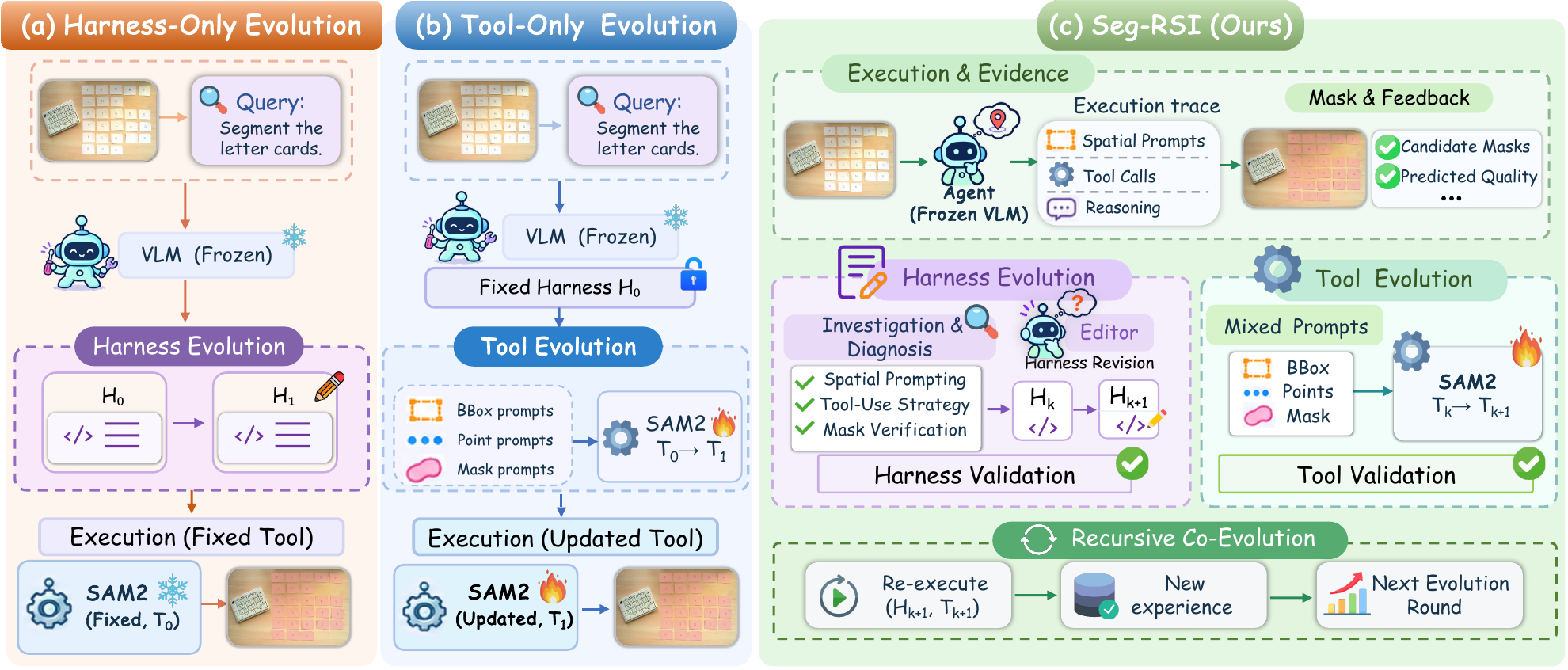}
\caption{\textbf{From isolated optimization to harness-tool co-evolution.}
Unlike harness-only or tool-only optimization, Seg-RSI recursively co-evolves both components through execution experience, enabling coordinated improvement of agent tool-use behavior and segmentation capabilities while keeping the underlying VLM frozen.}
\label{fig:co_evolution_motivation}
\end{figure*}

Reasoning segmentation aims to identify and segment objects described by complex natural-language instructions, often requiring semantic understanding and contextual reasoning~\cite{lai2024lisa,gao2026reason}. Recent advances in vision-language models (VLMs) and promptable segmentation models have enabled agentic approaches that interact with segmentation tools through spatial prompts and iterative feedback~\cite{you2025seg,ye2025evolving}. Unlike direct mask prediction, these systems allow agents to inspect intermediate results and iteratively refine their predictions. Consequently, successful segmentation depends not only on understanding the target but also on how effectively the agent interacts with the segmentation tool.

Segmentation failures in agentic systems can arise at multiple stages, including incorrect target localization, ineffective prompting, inaccurate tool predictions, and inappropriate candidate selection. These failures reflect the interplay between agent tool-use strategies and segmentation capabilities. However, existing approaches often optimize agent tool-use strategies or segmentation models in isolation, without fully considering how improvements to one component affect the other. Evolving the harness changes the spatial prompts received by the tool, while evolving the tool changes the feedback available for subsequent agent decisions. Consequently, optimizing either component against a fixed counterpart may not fully account for their changing interactions. This raises a central question: \emph{How can an agentic segmentation system learn from execution trajectories and recursively improve both its executable harness and segmentation tool?}

To address this challenge, we propose \textbf{Seg-RSI}, a recursive Harness-Tool Co-Evolution framework that jointly improves an executable agent harness and a trainable segmentation tool while keeping the underlying VLM frozen. As illustrated in Figure~\ref{fig:co_evolution_motivation}, Seg-RSI comprises two complementary evolution mechanisms. \textbf{Experience-Guided Harness Evolution} investigates execution trajectories, develops evidence-grounded interaction diagnoses, and translates these diagnoses into executable harness revisions that guide the agent's tool-use behavior. \textbf{Agent-Conditioned Tool Evolution} then optimizes the segmentation tool using qualified spatial prompts generated by the evolved agent and ground-truth supervision. Together, these mechanisms improve how the agent uses the tool and how the tool responds to the evolving agent.

Crucially, the two evolution processes form a recursive loop rather than independent optimization stages. Harness revisions and tool updates are evaluated through complete-agent segmentation performance, ensuring that both are optimized toward a shared system-level objective. The updated harness-tool pair then generates new execution experience to guide the next round of evolution. In this way, Seg-RSI establishes a recursive feedback loop in which harness evolution and tool evolution continuously inform and reinforce each other.

We evaluate Seg-RSI on four reasoning segmentation benchmarks: ReasonSeg~\cite{lai2024lisa}, ReasonSegX~\cite{yun2026starsegmentreasoner}, SGDR~\cite{gao2026reason}, and LensBench~\cite{fu2026xiaomi}. Despite evolving exclusively on ReasonSeg, Seg-RSI achieves average gains of 4.77 percentage points in cIoU and 2.19 in gIoU over Seg-RSI (Base), improving both metrics on all four benchmarks. Further evaluations on five medical out-of-distribution benchmarks show promising cross-domain generalization without medical-specific adaptation.

Our contributions are threefold:
\begin{itemize}[nosep]
    \item We propose \textbf{Seg-RSI}, a recursive Harness-Tool Co-Evolution framework that co-evolves an executable agent harness and a trainable segmentation tool while keeping the underlying VLM frozen.
    \item We develop Experience-Guided Harness Evolution to revise the executable agent harness from execution evidence, and Agent-Conditioned Tool Evolution to adapt the segmentation tool to prompts generated by the agent under the evolved harness.
    \item We demonstrate consistent improvements across four reasoning segmentation benchmarks and promising generalization to five medical OOD benchmarks, with evolution conducted exclusively on ReasonSeg.
\end{itemize}

%% file: 02_related_work.tex
\section{Related Work}
\label{sec:related}

\subsection{Reasoning Segmentation}

Reasoning segmentation extends referring segmentation to complex natural-language instructions requiring semantic understanding, contextual reasoning, and pixel-level grounding. Early methods, including LAVT~\cite{yang2022lavt}, LISA~\cite{lai2024lisa}, PixelLM~\cite{ren2024pixellm}, and GLaMM~\cite{rasheed2024glammpixelgroundinglarge}, establish vision-language architectures for text-guided segmentation. LISA connects multimodal language representations to mask prediction through a segmentation token, while GLaMM associates generated language with pixel-level object masks~\cite{lai2024lisa,rasheed2024glammpixelgroundinglarge}. These designs connect linguistic understanding with dense visual outputs, providing a foundation for identifying targets described through implicit intent and contextual information. Recent approaches, such as Seg-Zero~\cite{liu2025seg}, Seg-R1~\cite{you2025seg}, VisionReasoner~\cite{liu2025visionreasoner}, and LENS~\cite{zhu2026lens}, further enhance spatial reasoning and segmentation through reinforcement learning. Meanwhile, promptable segmentation models, including SAM~\cite{kirillov2023segment} and SAM 2~\cite{ravi2025sam}, enable flexible mask generation from spatial prompts. Rea2Seg~\cite{gao2026reason} further explores candidate generation and comparative reasoning to improve segmentation predictions. While these methods primarily focus on model capabilities or inference-time reasoning, Seg-RSI investigates persistent system-level improvement through recursive Harness-Tool Co-Evolution.

\subsection{Agent Harness Evolution}

Recent studies have explored improving agent systems through the evolution of executable harnesses that govern tool use, observations, and decision-making. Self-Harness~\cite{zhang2026self} introduces automated harness improvement by analyzing execution failures, proposing behavioral revisions, and validating candidate updates. RRSI~\cite{xia2026rrsi} further improves the generalizability of recursive harness evolution through regularized candidate generation and selection. In reasoning segmentation, Evol-SAM3~\cite{ye2025evolving} explores a related direction through inference-time evolutionary prompting, iteratively refining spatial prompt hypotheses without modifying model parameters. Harness evolution changes the executable instructions and interaction logic surrounding a model. In a segmentation agent, these changes also affect the boxes, points, and image views supplied to the tool. Conversely, changes to the segmentation tool affect the masks and quality feedback available to subsequent agent decisions. This dependence motivates evaluating candidate harnesses and tools within the complete system. Building on these advances, Seg-RSI extends recursive self-improvement to Harness-Tool Co-Evolution, where execution experience guides harness revisions and the evolved agent provides spatial prompts for segmentation tool optimization.

%% file: 03_method.tex
\section{Method}
\label{sec:method}

\begin{figure*}[t]
\centering
\includegraphics[width=\textwidth]{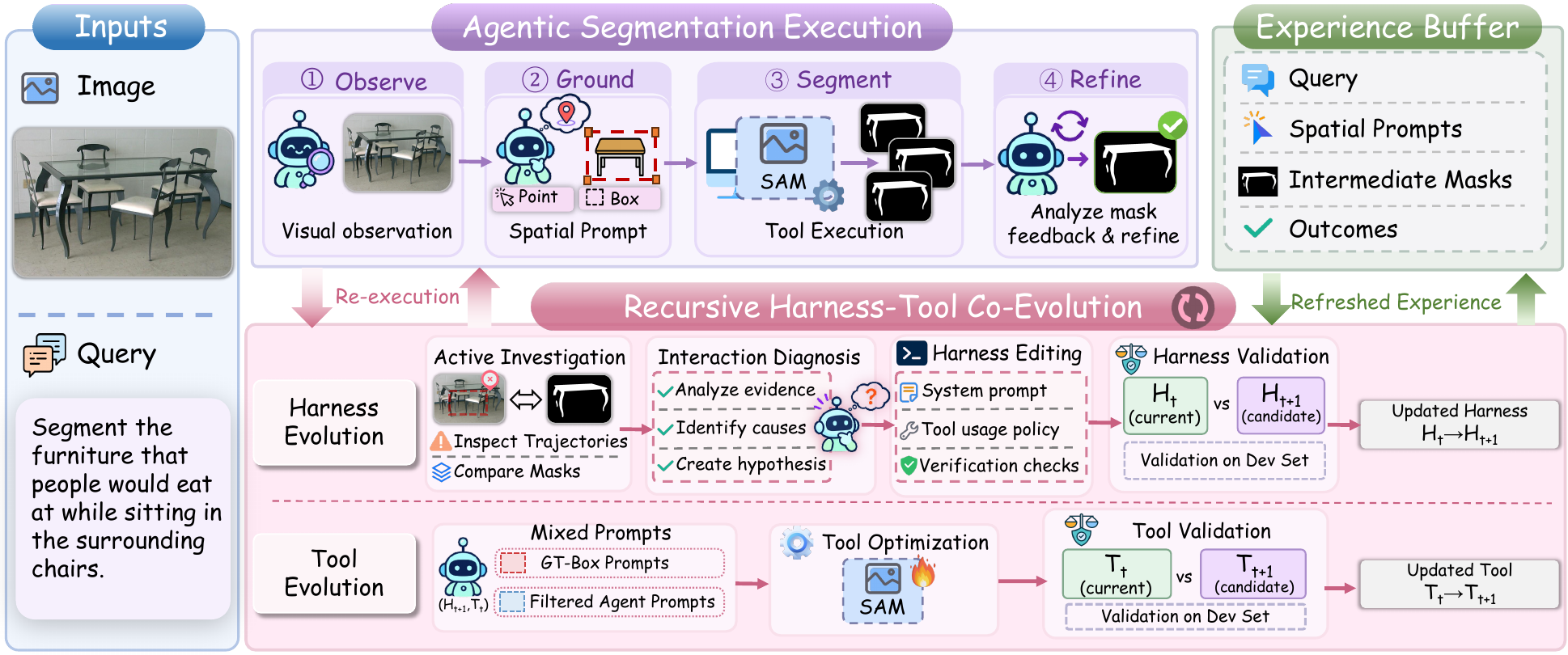}
\caption{\textbf{Overview of Seg-RSI.}
Execution experience guides harness evolution, while the evolved agent
provides spatial prompts for segmentation tool evolution. The updated
harness-tool pair generates new experience for subsequent rounds,
forming a recursive co-evolution loop with a frozen VLM.}
\label{fig:seg_rsi_overview}
\end{figure*}

Seg-RSI improves agentic reasoning segmentation through recursive
Harness-Tool Co-Evolution. It evolves two complementary components:
an executable harness that governs how a frozen VLM interacts with
segmentation tools, and a trainable segmentation model that produces
masks from the agent's spatial prompts. Seg-RSI alternates
experience-guided harness evolution and agent-conditioned tool
evolution, selecting both components through a shared end-to-end
objective. The retained system then generates new execution experience
for the next evolution round, as illustrated in
Figure~\ref{fig:seg_rsi_overview}.

\subsection{Harness-Tool Co-Evolution: Overview}
\label{sec:method_overview}

Given an image $I$ and a natural-language query $q$, the agent produces a segmentation mask $\hat y$ and an execution trajectory $\tau$:
\begin{equation}
(\hat y,\tau)=\mathcal A(I,q;\theta,H,T,B),
\label{eq:agent}
\end{equation}
where $\theta$ denotes the frozen VLM parameters, $H$ the executable harness, $T$ the SAM2 segmentation tool~\cite{ravi2025sam}, and $B$ the execution budget. The harness governs spatial prompting, tool invocation, mask verification, and refinement, while the tool generates candidate masks and quality scores. The execution trajectory $\tau$ records the resulting interactions and observations.

Harness and tool evolution share a common system-level criterion. Let $\hat y_i$ denote the final mask predicted with harness $H$ and tool $T$ for sample $(I_i,q_i,y_i)$ in the held-out development set $\mathcal D_{\mathrm{dev}}$. We evaluate the complete system using
\begin{equation}
J(H,T)=\frac{1}{|\mathcal D_{\mathrm{dev}}|}
\sum_{i=1}^{|\mathcal D_{\mathrm{dev}}|}
\operatorname{IoU}(\hat y_i,y_i).
\label{eq:fitness}
\end{equation}
Candidate harness and tool updates are evaluated end-to-end and retained only when they improve $J$. Harness search and tool training use the same training split, with $\mathcal D_H$ supplying diagnostic experience and $\mathcal D_T$ supplying supervised prompt-mask pairs. The development set is reserved for candidate evaluation and version selection.

\subsection{Experience-Guided Harness Evolution}
\label{sec:harness_evolution}

\paragraph{Active Investigation and Interaction Diagnosis.}
At evolution round $k$, we execute the current harness-tool pair $(H_k,T_k)$ on the harness-evolution training set $\mathcal D_H$ to collect execution experience:
\begin{equation}
\mathcal E_k=\{(I_i,q_i,y_i,\tau_i^{(k)})\}_{i=1}^{|\mathcal D_H|}.
\label{eq:experience}
\end{equation}
An editor analyzes execution trajectories, intermediate masks, training annotations, and previous investigation outcomes to identify potential causes of segmentation failures. Beyond inspecting recorded trajectories, the editor can actively investigate failures by replaying executions and testing alternative spatial prompts, such as boxes, points, and image crops.

These interventions help distinguish different failure modes. For example, improved masks under corrected boxes suggest localization errors, whereas correctly generated but unselected masks indicate potential issues in candidate selection. Poor masks under accurate spatial prompts may instead reveal limitations of the segmentation tool. Based on this evidence, the editor formulates an \emph{interaction diagnosis} describing the suspected failure, its supporting observations, and a proposed behavioral improvement. It also identifies \emph{target cases} to improve and \emph{anchor cases} whose behavior should be preserved. Training annotations and diagnostic interventions are available only during offline evolution, not during inference.

\paragraph{Executable Harness Revision.}
The editor translates the interaction diagnosis into an executable harness modification:
\begin{equation}
\begin{aligned}
d_k&=\operatorname{Diagnose}(H_k,T_k,\mathcal E_k),\\
\widetilde H_k&=\operatorname{Revise}(H_k,d_k).
\end{aligned}
\label{eq:harness_edit}
\end{equation}
Candidate revisions can modify agent instructions, observation organization, spatial prompting, mask verification, refinement, and stopping strategies, while preserving the tool interfaces and execution budget $B$. The diagnosis is stored as a structured record linking execution evidence to a failure hypothesis, a proposed behavioral change, and its predicted effect on target and anchor cases. The editor uses this record to formulate an editing plan and implement the candidate revision. Previous diagnoses, plans, and revision outcomes remain available to guide subsequent proposals. Additional details of the editing interface and diagnostic records are provided in Appendix~\ref{sec:diagnosis_records}.

\paragraph{System-Level Selection.}
Each candidate harness first undergoes interface checks and preliminary evaluation on target, anchor, and additional training cases. Valid candidates are then evaluated on the held-out development set with the segmentation tool $T_k$ fixed. Following the shared system-level criterion defined in Sec.~\ref{sec:method_overview}, we retain a candidate only if it improves end-to-end segmentation performance:
\begin{equation}
H_{k+1}=
\begin{cases}
\widetilde H_k, & J(\widetilde H_k,T_k)>J(H_k,T_k),\\
H_k, & \text{otherwise}.
\end{cases}
\label{eq:harness_selection}
\end{equation}
The validation results are fed back to the editor to inform subsequent revisions, ensuring that harness evolution is guided by both execution evidence and measured system-level improvement.

\subsection{Agent-Conditioned Tool Evolution}
\label{sec:tool_evolution}

\paragraph{Agent-Prompt Collection and Filtering.}
After selecting $H_{k+1}$, we execute $(H_{k+1},T_k)$ on the tool-evolution training set $\mathcal D_T$. From each final selected candidate, we collect its effective bounding box, signed points, and image view, paired with the corresponding ground-truth mask. Let $\widetilde{\mathcal P}_{\mathrm{ag}}^{(k+1)}$ denote the collected prompts. For prompts $p_i$ in this pool, we retain those satisfying the following spatial agreement criterion:
\begin{equation}
\mathcal P_{\mathrm{ag}}^{(k+1)}
=\left\{p_i:\operatorname{IoU}(b_i,b_i^{\mathrm{gt}})\geq\eta\right\},
\label{eq:prompt_filter}
\end{equation}
where $b_i$ is the agent-generated box, $b_i^{\mathrm{gt}}$ is the tight ground-truth box in the same image view, and $\eta=0.7$. Only prompts with nonempty targets and qualifying boxes are retained. For cropped views, we crop the target mask to the same image region before deriving its bounding box. The retained examples preserve the effective box and accumulated positive and negative points associated with the agent's selected candidate. This filtering reduces localization mismatches while preserving the evolved agent's spatial prompting behavior for tool optimization.

\paragraph{Segmentation Tool Optimization.}
We fine-tune the mask decoder of the current segmentation tool $T_k$, while keeping the image and prompt encoders frozen. To combine accurate reference prompts with actual agent-generated inputs, we sample equally from ground-truth box prompts and qualified agent prompts:
\begin{equation}
P_k(p)=\tfrac12 P_{\mathrm{gt}}(p)
+\tfrac12 P_{\mathrm{ag}}^{(k+1)}(p).
\label{eq:prompt_mixture}
\end{equation}
The former provide accurately localized prompts, while the latter expose the decoder to the spatial inputs produced by the evolved harness. Both prompt sources are constructed from the tool-evolution training set. The qualified agent-prompt pool remains fixed within each tool-evolution stage and is recollected from the retained system in the next round. We optimize the decoder using ground-truth mask supervision and retain intermediate checkpoints as candidate tools.

For mask logits $z_j$ and quality scores $s_j$ ($j=1,2,3$), the component losses are:
\begin{equation*}
\begin{aligned}
\ell_j &= \mathcal L_{\mathrm{Dice}}(\sigma(z_j),y)
+\tfrac12\mathcal L_{\mathrm{BCE}}(z_j,y),\\
\mathcal L_q &= \frac{1}{3}\sum_{j=1}^3|s_j-u_j|.
\end{aligned}
\end{equation*}
The total objective is
\begin{equation}
\mathcal L_{\mathrm{tool}}=\min_{j\in\{1,2,3\}}\ell_j
+\lambda_q\mathcal L_q,
\label{eq:tool_loss}
\end{equation}
where $u_j$ is the IoU of the thresholded mask against the ground truth, and $\lambda_q=0.1$. Segmentation supervision uses the minimum-loss candidate; quality-score supervision applies to all three candidates to support subsequent mask selection.

\paragraph{Fixed-Prompt Screening and System-Level Selection.}
We adopt a two-stage evaluation to select the updated tool. First, we collect development-set prompts using $(H_{k+1},T_k)$ and replay identical spatial inputs across candidate tools. The same boxes, signed points, and image views are replayed for every checkpoint. Predicted masks are mapped back to the original image coordinates, and the highest-scoring mask for each prompt is used to compute replay gIoU. The best-performing checkpoint is nominated as $\widetilde T_k$.

Fixed-prompt replay measures tool improvements under identical inputs, while end-to-end evaluation captures how updated tool outputs affect subsequent agent decisions. We therefore evaluate $\widetilde T_k$ within the complete system, keeping $H_{k+1}$ fixed:
\begin{equation}
T_{k+1}=
\begin{cases}
\widetilde T_k, & J(H_{k+1},\widetilde T_k)>J(H_{k+1},T_k),\\
T_k, & \text{otherwise}.
\end{cases}
\label{eq:tool_selection}
\end{equation}
The candidate is retained only if it improves the shared system-level criterion, ensuring that tool evolution benefits the complete agentic segmentation system.

\subsection{Recursive Harness-Tool Co-Evolution}
\label{sec:recursive_coevolution}

Seg-RSI integrates harness and tool evolution into a recursive loop, where each component is updated based on the current state of the other. At evolution round $k$, execution experience guides harness revision, the updated harness provides spatial prompts for tool evolution, and the resulting system generates new experience for subsequent evolution. This process is formulated as
\begin{equation}
\boxed{\begin{aligned}
H_{k+1}&=\operatorname{Evolve}_H(H_k\mid T_k,\mathcal E_k),\\
T_{k+1}&=\operatorname{Evolve}_T
(T_k\mid H_{k+1},\mathcal P_{\mathrm{ag}}^{(k+1)}),\\
\mathcal E_{k+1}&=\operatorname{Execute}
(\theta,H_{k+1},T_{k+1};\mathcal D_H,B).
\end{aligned}}
\label{eq:coevolution}
\end{equation}
Both evolution operators include candidate generation and system-level selection, retaining the current component when no improvement is achieved. The agent-generated prompt pool is collected using $(H_{k+1},T_k)$ before tool optimization.

After each round, the retained harness-tool pair is re-executed to refresh the experience available for subsequent evolution. The editor uses updated trajectories and previous investigation outcomes to identify remaining or newly emerging failure patterns. In this way, improvements to one component alter the conditions for evolving the other, enabling their continued adaptation through execution feedback.

After $K$ rounds, the retained pair $(H_K,T_K)$ is deployed with the frozen VLM. Training annotations and diagnostic interventions are restricted to offline evolution and are not available during inference.

%% file: 04_experiments.tex
\section{Experiments}
\label{sec:experiments}

We evaluate segmentation performance and cross-domain generalization,
analyze the contributions of harness and tool evolution, and examine
how execution behavior changes during recursive co-evolution.

\begin{table*}[!t]
\centering
\caption{\textbf{Segmentation performance across reasoning segmentation and medical benchmarks.}
(a) ReasonSeg and three cross-benchmark evaluation sets.
(b) Five medical OOD benchmarks.
Results are reported as gIoU and cIoU (\%). Seg-RSI (Base) uses the initial harness and original SAM2 checkpoint before evolution. Seg-RSI (Final) is the final configuration retained through development-set selection. Best and second-best results are bold and underlined, respectively. Green/red values indicate percentage-point changes relative to Seg-RSI (Base).}
\label{tab:main_results}
\footnotesize
\setlength{\tabcolsep}{0.5pt}
\renewcommand{\arraystretch}{1.0}
\noindent\textbf{(a) Reasoning Segmentation Benchmarks}\\[2pt]
\begin{tabularx}{\textwidth}{@{}>{\raggedright\arraybackslash}p{0.18\textwidth}*{8}{Y}@{}}
\toprule
\multirow{3}{*}{\textbf{Method}} & \multicolumn{2}{c}{\textbf{In-Domain}} & \multicolumn{6}{c}{\textbf{Cross-Benchmark}} \\
\cmidrule(lr){2-3}\cmidrule(lr){4-9}
& \multicolumn{2}{c}{\textbf{ReasonSeg}} & \multicolumn{2}{c}{\textbf{ReasonSeg-X}} & \multicolumn{2}{c}{\textbf{SGDR}} & \multicolumn{2}{c}{\textbf{LensBench}} \\
& \SegScore{gIoU} & \SegScore{cIoU} & \SegScore{gIoU} & \SegScore{cIoU} & \SegScore{gIoU} & \SegScore{cIoU} & \SegScore{gIoU} & \SegScore{cIoU} \\
\midrule
LAVT~\cite{yang2022lavt} & \SegScore{16.41} & \SegScore{18.93} & \SegScore{11.32} & \SegScore{12.32} & \SegScore{20.13} & \SegScore{13.82} & \SegScore{13.57} & \SegScore{8.78} \\
LISA~\cite{lai2024lisa} & \SegScore{42.84} & \SegScore{45.58} & \SegScore{22.00} & \SegScore{24.20} & \SegScore{27.35} & \SegScore{21.25} & \SegScore{38.38} & \SegScore{35.97} \\
GLaMM-RefSeg~\cite{rasheed2024glammpixelgroundinglarge} & \SegScore{42.22} & \SegScore{39.34} & \SegScore{22.15} & \SegScore{22.05} & \SegScore{33.60} & \SegScore{23.11} & \SegScore{33.31} & \SegScore{20.05} \\
PixelLM~\cite{ren2024pixellm} & \SegScore{44.41} & \SegScore{39.29} & \SegScore{19.50} & \SegScore{18.99} & \SegScore{24.60} & \SegScore{20.81} & \SegScore{39.38} & \SegScore{33.68} \\
Seg-Zero~\cite{liu2025seg} & \SegScore{57.46} & \SegScore{51.53} & \SegScore{41.86} & \SegScore{34.92} & \SegScore{49.69} & \SegScore{48.55} & \SegScore{55.61} & \SegScore{42.53} \\
LENS-CoT~\cite{zhu2026lens} & \SegScore{55.80} & \SegScore{52.97} & \SegScore{30.14} & \SegScore{28.21} & \SegScore{45.89} & \SegScore{36.01} & \SegScore{46.58} & \SegScore{35.29} \\
VisionReasoner~\cite{liu2025visionreasoner} & \SegScore{62.34} & \SegScore{56.00} & \SegScore{42.01} & \SegScore{33.09} & \SegScore{41.14} & \SegScore{44.05} & \SegScore{\textbf{64.30}} & \SegScore{\textbf{56.75}} \\
HyperSeg~\cite{wei2024hyperseg} & \SegScore{20.41} & \SegScore{22.30} & \SegScore{8.75} & \SegScore{7.31} & \SegScore{13.48} & \SegScore{9.81} & \SegScore{14.92} & \SegScore{4.03} \\
Seg-R1~\cite{you2025seg} & \SegScore{36.89} & \SegScore{26.75} & \SegScore{29.10} & \SegScore{21.57} & \SegScore{42.00} & \SegScore{25.69} & \SegScore{40.96} & \SegScore{29.75} \\
Rea$^2$Seg~\cite{gao2026reason} & \SegScore{53.35} & \SegScore{49.60} & \SegScore{30.29} & \SegScore{25.59} & \SegScore{52.77} & \SegScore{41.44} & \SegScore{45.13} & \SegScore{34.24} \\
Self-Harness + SAM2~\cite{zhang2026self} & \SegScore{59.10} & \SegScore{50.67} & \SegScore{42.01} & \SegScore{32.42} & \SegScore{50.11} & \SegScore{51.90} & \SegScore{57.06} & \SegScore{36.03} \\
RRSI + SAM2~\cite{xia2026rrsi} & \SegScore{59.74} & \SegScore{51.87} & \SegScore{41.67} & \SegScore{32.43} & \SegScore{50.65} & \SegScore{56.09} & \SegScore{56.89} & \SegScore{40.60} \\
EVOL-SAM3~\cite{ye2025evolving} & \SegScore{\textbf{67.21}} & \SegScore{\textbf{59.75}} & \SegScore{40.04} & \SegScore{34.04} & \SegScore{46.62} & \SegScore{40.37} & \SegScore{54.93} & \SegScore{37.80} \\
\midrule
Seg-RSI (Base) & \SegScore{60.02} & \SegScore{52.05} & \SegScore{\underline{45.05}} & \SegScore{\underline{36.00}} & \SegScore{\underline{54.18}} & \SegScore{\underline{60.56}} & \SegScore{57.01} & \SegScore{37.14} \\
\rowcolor{SegFinalBlue}
\textbf{Seg-RSI (Final)} & \SegUp{\underline{63.40}}{3.38} & \SegUp{\underline{58.98}}{6.93} & \SegUp{\textbf{46.17}}{1.12} & \SegUp{\textbf{37.39}}{1.39} & \SegUp{\textbf{56.88}}{2.70} & \SegUp{\textbf{62.76}}{2.20} & \SegUp{\underline{58.57}}{1.56} & \SegUp{\underline{45.68}}{8.54} \\
\bottomrule
\end{tabularx}
\par\vspace{10pt}
\noindent\textbf{(b) Medical OOD Benchmarks}\\[2pt]
\begin{tabularx}{\textwidth}{@{}>{\raggedright\arraybackslash}p{0.18\textwidth}*{10}{Y}@{}}
\toprule
\multirow{2}{*}{\textbf{Method}} & \multicolumn{2}{c}{\textbf{BUSI-Single}} & \multicolumn{2}{c}{\textbf{ISIC2016}} & \multicolumn{2}{c}{\textbf{Kvasir-SEG}} & \multicolumn{2}{c}{\textbf{CXRMask}} & \multicolumn{2}{c}{\textbf{BTCV}} \\
\cmidrule(lr){2-3}\cmidrule(lr){4-5}\cmidrule(lr){6-7}\cmidrule(lr){8-9}\cmidrule(lr){10-11}
& \SegScore{gIoU} & \SegScore{cIoU} & \SegScore{gIoU} & \SegScore{cIoU} & \SegScore{gIoU} & \SegScore{cIoU} & \SegScore{gIoU} & \SegScore{cIoU} & \SegScore{gIoU} & \SegScore{cIoU} \\
\midrule
LAVT~\cite{yang2022lavt} & \SegScore{24.32} & \SegScore{17.80} & \SegScore{19.66} & \SegScore{13.18} & \SegScore{42.62} & \SegScore{33.91} & \SegScore{1.29} & \SegScore{1.31} & \SegScore{4.20} & \SegScore{7.16} \\
LISA~\cite{lai2024lisa} & \SegScore{41.39} & \SegScore{36.20} & \SegScore{64.58} & \SegScore{54.24} & \SegScore{63.51} & \SegScore{59.23} & \SegScore{16.03} & \SegScore{22.05} & \SegScore{3.81} & \SegScore{5.12} \\
GLaMM-RefSeg~\cite{rasheed2024glammpixelgroundinglarge} & \SegScore{31.77} & \SegScore{29.62} & \SegScore{59.78} & \SegScore{34.58} & \SegScore{43.11} & \SegScore{34.92} & \SegScore{13.68} & \SegScore{22.99} & \SegScore{4.61} & \SegScore{6.11} \\
PixelLM~\cite{ren2024pixellm} & \SegScore{21.37} & \SegScore{16.09} & \SegScore{70.66} & \SegScore{52.25} & \SegScore{19.59} & \SegScore{18.38} & \SegScore{6.40} & \SegScore{7.44} & \SegScore{4.23} & \SegScore{5.38} \\
Seg-Zero~\cite{liu2025seg} & \SegScore{58.10} & \SegScore{48.48} & \SegScore{70.39} & \SegScore{68.87} & \SegScore{68.48} & \SegScore{62.02} & \SegScore{46.38} & \SegScore{40.06} & \SegScore{7.15} & \SegScore{10.32} \\
LENS-CoT~\cite{zhu2026lens} & \SegScore{55.22} & \SegScore{53.51} & \SegScore{\underline{72.13}} & \SegScore{67.35} & \SegScore{69.66} & \SegScore{66.46} & \SegScore{52.10} & \SegScore{51.84} & \SegScore{7.33} & \SegScore{10.02} \\
VisionReasoner~\cite{liu2025visionreasoner} & \SegScore{59.14} & \SegScore{47.83} & \SegScore{68.64} & \SegScore{65.43} & \SegScore{68.58} & \SegScore{64.31} & \SegScore{61.94} & \SegScore{58.92} & \SegScore{5.93} & \SegScore{9.52} \\
HyperSeg~\cite{wei2024hyperseg} & \SegScore{9.94} & \SegScore{9.36} & \SegScore{28.12} & \SegScore{17.99} & \SegScore{15.85} & \SegScore{15.87} & \SegScore{18.14} & \SegScore{18.07} & \SegScore{1.68} & \SegScore{1.67} \\
Seg-R1~\cite{you2025seg} & \SegScore{49.50} & \SegScore{42.42} & \SegScore{66.25} & \SegScore{61.15} & \SegScore{50.17} & \SegScore{43.30} & \SegScore{39.86} & \SegScore{40.48} & \SegScore{4.64} & \SegScore{6.96} \\
Rea$^2$Seg~\cite{gao2026reason} & \SegScore{53.09} & \SegScore{36.74} & \SegScore{70.27} & \SegScore{58.35} & \SegScore{65.41} & \SegScore{47.59} & \SegScore{45.15} & \SegScore{44.64} & \SegScore{9.49} & \SegScore{7.55} \\
Self-Harness + SAM2~\cite{zhang2026self} & \SegScore{60.76} & \SegScore{52.53} & \SegScore{71.41} & \SegScore{70.33} & \SegScore{77.65} & \SegScore{73.53} & \SegScore{64.87} & \SegScore{59.95} & \SegScore{24.09} & \SegScore{28.54} \\
RRSI + SAM2~\cite{xia2026rrsi} & \SegScore{61.71} & \SegScore{\underline{54.43}} & \SegScore{71.56} & \SegScore{\underline{70.65}} & \SegScore{\underline{78.61}} & \SegScore{\underline{76.70}} & \SegScore{\underline{64.90}} & \SegScore{\underline{59.99}} & \SegScore{24.05} & \SegScore{28.20} \\
EVOL-SAM3~\cite{ye2025evolving} & \SegScore{47.89} & \SegScore{31.96} & \SegScore{69.64} & \SegScore{46.40} & \SegScore{63.30} & \SegScore{56.09} & \SegScore{30.00} & \SegScore{22.75} & \SegScore{24.79} & \SegScore{26.99} \\
\midrule
Seg-RSI (Base) & \SegScore{\underline{61.88}} & \SegScore{53.49} & \SegScore{71.25} & \SegScore{69.85} & \SegScore{77.95} & \SegScore{73.87} & \SegScore{62.76} & \SegScore{57.47} & \SegScore{\underline{26.07}} & \SegScore{\underline{34.11}} \\
\rowcolor{SegFinalBlue}
\textbf{Seg-RSI (Final)} & \SegUp{\textbf{62.13}}{0.25} & \SegUp{\textbf{56.25}}{2.76} & \SegUp{\textbf{79.65}}{8.40} & \SegUp{\textbf{77.86}}{8.01} & \SegUp{\textbf{80.03}}{2.08} & \SegUp{\textbf{77.42}}{3.55} & \SegUp{\textbf{68.94}}{6.18} & \SegUp{\textbf{64.02}}{6.55} & \SegUp{\textbf{26.33}}{0.26} & \SegUp{\textbf{34.50}}{0.39} \\
\bottomrule
\end{tabularx}
\end{table*}

\subsection{Experimental Setup}
\label{sec:exp_setup}

\paragraph{Benchmarks and Evaluation Protocol.}
We conduct harness and tool evolution exclusively on ReasonSeg~\cite{lai2024lisa}, using its training split for evolution and development split for system selection. Evaluation is performed on the ReasonSeg test set and three additional benchmarks: ReasonSegX~\cite{yun2026starsegmentreasoner}, SGDR~\cite{gao2026reason}, and LensBench~\cite{fu2026xiaomi}, without benchmark-specific adaptation. We further evaluate generalization on five medical benchmarks: BUSI-Single~\cite{ALDHABYANI2020104863}, ISIC2016~\cite{gutman2016skinlesionanalysismelanoma}, Kvasir-SEG~\cite{jha2019kvasirsegsegmentedpolypdataset}, CXRMask~\cite{jaeger2014two}, and BTCV~\cite{harrigr_2015}. No medical-specific training or ground-truth spatial prompts are used by Seg-RSI at inference. Dataset details and evaluation protocols are provided in Appendix~\ref{sec:dataset_protocols}.

\paragraph{Models and Implementation.}
The agent and editor use \texttt{deepseek-flash}~\cite{deepseek-v-4-1-flash} with temperature zero, and the segmentation tool is initialized from SAM2 Hiera-Large~\cite{ravi2025sam}. The VLM remains frozen throughout evolution, while the executable harness and SAM2 mask decoder are updated over ten rounds. All candidate updates are selected using end-to-end gIoU on ReasonSeg Dev. Additional implementation and training details are provided in Appendix~\ref{sec:evolution_protocol}.

\paragraph{Baselines.}
Table~\ref{tab:main_results} includes segmentation models and reasoners, harness-evolution methods, and inference-time evolutionary prompting. We adapt Self-Harness~\cite{zhang2026self} and RRSI~\cite{xia2026rrsi} to segmentation with SAM2. EVOL-SAM3~\cite{ye2025evolving} uses Qwen2.5-VL with SAM3 and evolves spatial prompts during inference. Seg-RSI (Base) uses our initial harness and original SAM2 checkpoint; comparing it with Seg-RSI (Final) measures the change produced by harness-tool co-evolution within our system.

\paragraph{Evaluation Metrics.}
We report generalized IoU (gIoU), the mean per-task mask IoU, and cumulative IoU (cIoU), computed from pooled intersections and unions. Both metrics are reported as percentages. Cross-benchmark averages assign equal weight to each benchmark, and improvements are expressed in percentage points (pp).

\begin{table*}[!t]
\centering
\caption{\textbf{Ablation results of Seg-RSI.}
We examine the effects of harness evolution, tool evolution, and recursive experience refresh. Staged Evolution evolves the harness first and subsequently updates the tool using a fixed prompt pool. Results are gIoU and cIoU (\%). Best and second-best scores are bold and underlined, respectively.}
\label{tab:single_component_ablations}
\footnotesize
\setlength{\tabcolsep}{0.5pt}
\begin{tabularx}{\textwidth}{@{}>{\raggedright\arraybackslash}p{0.18\textwidth}*{8}{Y}@{}}
\toprule
\multirow{2}{*}{\textbf{Setting}} & \multicolumn{2}{c}{ReasonSeg} & \multicolumn{2}{c}{ReasonSeg-X} & \multicolumn{2}{c}{SGDR} & \multicolumn{2}{c}{LensBench} \\
\cmidrule(lr){2-3}\cmidrule(lr){4-5}\cmidrule(lr){6-7}\cmidrule(lr){8-9}
& \SegScore{gIoU} & \SegScore{cIoU} & \SegScore{gIoU} & \SegScore{cIoU} & \SegScore{gIoU} & \SegScore{cIoU} & \SegScore{gIoU} & \SegScore{cIoU} \\
\midrule
Seg-RSI (Base) &  \SegScore{60.02} & \SegScore{52.05} & \SegScore{\underline{45.05}} & \SegScore{\underline{36.00}} & \SegScore{54.18} & \SegScore{60.56} & \SegScore{57.01} & \SegScore{37.14} \\
w/o Tool Evolution &  \SegScore{60.00} & \SegScore{55.18} & \SegScore{44.43} & \SegScore{35.63} & \SegScore{54.42} & \SegScore{\underline{61.89}} & \SegScore{\underline{58.54}} & \SegScore{44.31} \\
w/o Harness Evolution &  \SegScore{\underline{62.17}} & \SegScore{57.99} & \SegScore{43.83} & \SegScore{33.26} & \SegScore{\underline{56.38}} & \SegScore{59.78} & \SegScore{58.35} & \SegScore{38.89} \\
w/o GT-Box Prompts & \SegScore{61.79} & \SegScore{56.49} & \SegScore{43.27} & \SegScore{32.83} & \SegScore{55.55} & \SegScore{59.08} & \SegScore{57.15} & \SegScore{42.57} \\
Staged Evolution &  \SegScore{62.02} & \SegScore{\underline{58.69}} & \SegScore{42.58} & \SegScore{33.48} & \SegScore{54.48} & \SegScore{61.60} & \SegScore{57.64} & \SegScore{\underline{44.65}} \\
\rowcolor{SegFinalBlue}
\textbf{Seg-RSI (Final)} &  \SegScore{\textbf{63.40}} & \SegScore{\textbf{58.98}} & \SegScore{\textbf{46.17}} & \SegScore{\textbf{37.39}} & \SegScore{\textbf{56.88}} & \SegScore{\textbf{62.76}} & \SegScore{\textbf{58.57}} & \SegScore{\textbf{45.68}} \\
\bottomrule
\end{tabularx}
\end{table*}

\subsection{Main Results}
\label{sec:exp_main}

\paragraph{In-Domain Performance.}
Table~\ref{tab:main_results}(a) compares Seg-RSI with existing methods on reasoning segmentation benchmarks. On ReasonSeg, Seg-RSI achieves 63.40\% gIoU and 58.98\% cIoU, ranking second among the listed methods behind EVOL-SAM3 (67.21\% gIoU and 59.75\% cIoU). Compared with Seg-RSI (Base), Seg-RSI (Final) improves gIoU by 3.38 pp and cIoU by 6.93 pp, demonstrating the effectiveness of harness-tool co-evolution on the primary optimization benchmark.

\paragraph{Cross-Benchmark Transfer.}
Although Seg-RSI is evolved exclusively on ReasonSeg, its improvements extend to three additional benchmarks without further adaptation. As shown in Table~\ref{tab:main_results}(a), Seg-RSI achieves the best listed results in both metrics on SGDR and ReasonSegX. Relative to Seg-RSI (Base), both metrics improve on all three benchmarks, with a particularly large cIoU gain of 8.54 pp on LensBench. Across these benchmarks, the average gains are 1.79 pp in gIoU and 4.04 pp in cIoU. VisionReasoner remains stronger on LensBench, indicating that transfer performance varies across datasets and metrics.

\paragraph{Medical OOD Generalization.}
We further evaluate Seg-RSI on five medical segmentation benchmarks without medical-specific adaptation. Table~\ref{tab:main_results}(b) shows that Seg-RSI (Final) improves both gIoU and cIoU over Seg-RSI (Base) on all five benchmarks, achieving the highest scores on all ten metrics among the listed methods. Notable improvements include gains of 8.40/8.01 pp on ISIC2016 and 6.18/6.55 pp on CXRMask in gIoU/cIoU, respectively. Nevertheless, performance remains challenging on BTCV, where Seg-RSI reaches 26.33\% gIoU. These findings suggest that improvements learned through natural-image segmentation can transfer to medical imaging, although their magnitude depends on the target domain.

\subsection{Ablation Results}
\label{sec:exp_ablation}

\label{sec:exp_components}

\paragraph{Effect of Harness and Tool Evolution.}
We first investigate the contributions of harness and tool evolution by independently evolving each component while keeping the other fixed. As shown in Table~\ref{tab:single_component_ablations}, the variant without tool evolution improves ReasonSeg cIoU by 3.13 percentage points (pp) over Seg-RSI (Base), while the variant without harness evolution yields gains of 2.15 pp in gIoU and 5.94 pp in cIoU. On LensBench, however, harness-only evolution yields a larger cIoU gain than tool-only evolution (7.17 vs. 1.75 pp), reversing their relative gains on ReasonSeg. On ReasonSegX, both single-component variants score below Seg-RSI (Base) in both metrics, whereas Seg-RSI (Final) improves both. The complete framework outperforms the two single-component variants on all eight reported metrics. These results demonstrate that both harness and tool evolution contribute to segmentation performance, with their combined optimization achieving stronger overall results.

\paragraph{Effect of Recursive Co-Evolution.}
To examine the role of recursive co-evolution, we compare Seg-RSI (Final) with Staged Evolution under matched training budgets. Staged Evolution first evolves the harness and then continues optimizing the segmentation tool using a fixed agent-generated prompt pool, without further harness updates. In contrast, Seg-RSI alternates harness and tool evolution while refreshing execution experience across rounds. Seg-RSI achieves higher scores on all eight metrics, including ReasonSeg gIoU (63.40\% vs. 62.02\%) and cIoU (58.98\% vs. 58.69\%). It also improves both metrics on ReasonSegX, SGDR, and LensBench; LensBench gIoU/cIoU increases from 57.64\%/44.65\% to 58.57\%/45.68\%. These results support the effectiveness of the complete recursive framework.

\paragraph{Effect of Prompt Sources.}
The variant \emph{w/o GT-Box Prompts} trains the tool exclusively on qualified agent-generated prompts while retaining ground-truth mask supervision. As shown in Table~\ref{tab:single_component_ablations}, removing GT-box prompts reduces both gIoU and cIoU on all four benchmarks, with average decreases of 1.82 and 3.46 percentage points, respectively. The largest cIoU drops occur on ReasonSeg-X (4.56 pp) and SGDR (3.68 pp), while ReasonSeg and LensBench decrease by 2.49 and 3.11 pp. Both prompt sources use ground-truth mask supervision; the ablation changes the spatial inputs presented to the tool. GT-box prompts supply accurately localized inputs, while qualified agent prompts retain the evolved agent's box placement and point use. The consistent losses when removing GT-box prompts support retaining both sources during tool optimization.

\subsection{Evolution Dynamics and Execution Analysis}
\label{sec:exp_dynamics}

\begin{figure}[!t]
\centering
\includegraphics[width=\linewidth]{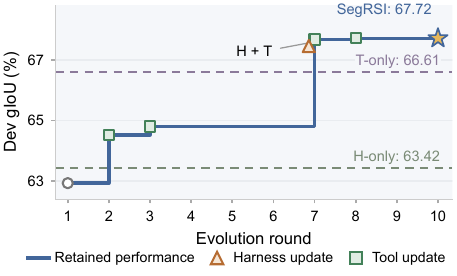}
\caption{\textbf{Co-evolution dynamics.} Development gIoU of the retained Seg-RSI system across evolution rounds. Markers indicate accepted harness and tool updates; dashed lines denote the final performance of Harness-only and Tool-only evolution.}
\label{fig:evolution_dynamics}
\end{figure}

\begin{figure}[!t]
\centering
\includegraphics[width=\linewidth]{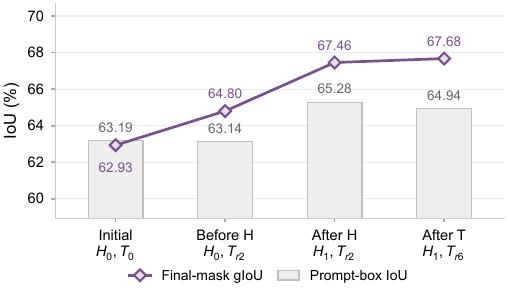}
\caption{\textbf{Changes in execution quality.} Prompt-box IoU (bars) and final-mask gIoU (diamonds) across the initial system and successive harness and tool updates.}
\label{fig:execution_quality}
\end{figure}

\paragraph{Evolution Progress.}
Figure~\ref{fig:evolution_dynamics} shows how retained system performance changes during evolution. Harness and tool updates contribute improvements at different stages, interspersed with periods in which the retained configuration remains unchanged.

\begin{table}[!htb]
\centering
\caption{\textbf{Tool-candidate development performance.} Candidate and retained-reference Dev gIoU (\%), their differences ($\Delta$, pp), and comparison-based selection decisions.}
\label{tab:tool_generations}
\footnotesize
\setlength{\tabcolsep}{0pt}
\renewcommand{\arraystretch}{1.0}
\begin{tabular}{@{}>{\centering\arraybackslash}p{0.1288\columnwidth}*{2}{>{\centering\arraybackslash}p{0.2024\columnwidth}}>{\centering\arraybackslash}p{0.184\columnwidth}>{\centering\arraybackslash}p{0.2024\columnwidth}@{}}
\toprule
\multirow{2}{*}{\textbf{Round}} & \multicolumn{2}{c}{\textbf{Dev gIoU (\%)}} & \multirow{2}{*}{\textbf{$\Delta$ (pp)}} & \multirow{2}{*}{\textbf{Decision}} \\
\cmidrule(lr){2-3}
& Parent & Candidate & & \\
\midrule
1 & 62.93 & 62.53 & $-0.40$ & Retain \\
2 & 62.93 & 64.52 & $+1.59$ & Accept \\
3 & 64.52 & 64.80 & $+0.28$ & Accept \\
4 & 64.80 & 64.64 & $-0.16$ & Retain \\
5 & 64.80 & 64.76 & $-0.04$ & Retain \\
6 & 64.80 & 64.34 & $-0.46$ & Retain \\
7 & 67.46 & 67.68 & $+0.22$ & Accept \\
8 & 67.68 & 67.72 & $+0.04$ & Accept \\
9 & 67.72 & 67.69 & $-0.03$ & Retain \\
10 & 67.72 & 65.06 & $-2.66$ & Retain \\
\bottomrule
\end{tabular}
\end{table}

\paragraph{Segmentation Tool Evolution.}
Table~\ref{tab:tool_generations} shows that tool-candidate improvements vary in magnitude. Positive gains range from 0.04 to 1.59 pp, while other candidates fall below their reference scores. These results indicate that additional decoder optimization does not invariably improve complete-agent performance, motivating system-level evaluation of candidate tools.

\paragraph{Changes in Execution Behavior.}
The accepted harness revision adds instructions to verify whether the segmented object matches the query's role or function, and to issue a corrected-box tool call when it does not. This revision makes semantic verification part of the tool-use instructions: a mask must correspond to the requested role or function, and a mismatch calls for a new spatial prompt. Figure~\ref{fig:execution_quality} includes the initial configuration $(H_0,T_0)$, with prompt-box IoU of 63.19\% and mask gIoU of 62.93\%. Around the harness revision, prompt-box IoU increases from 63.14\% to 65.28\%, while mask gIoU increases from 64.80\% to 67.46\%. After the tool update, mask gIoU reaches 67.68\% and prompt-box IoU is 64.94\%.

The harness update is accompanied by gains of 2.15 pp in prompt-box IoU and 2.66 pp in mask gIoU. The subsequent tool update adds 0.22 pp in mask gIoU while box IoU decreases by 0.35 pp, showing that final-mask quality does not simply track prompt-box overlap. Tool responses also enter subsequent agent observations, allowing execution to change even when the harness is fixed. Additional qualitative comparisons are provided in Appendix~\ref{sec:qualitative_cases}.

%% file: 06_conclusion.tex
\section{Conclusion}
\label{sec:conclusion}

In this work, we presented Seg-RSI, a recursive Harness-Tool Co-Evolution framework for agentic reasoning segmentation. Seg-RSI integrates Experience-Guided Harness Evolution and Agent-Conditioned Tool Evolution to jointly improve the executable harness and segmentation tool while keeping the underlying VLM frozen. Through system-level selection and iterative experience refresh, the two components recursively improve in response to their changing interactions. Evolving exclusively on ReasonSeg, Seg-RSI achieves consistent improvements in both gIoU and cIoU across four reasoning segmentation benchmarks and demonstrates promising generalization to five medical out-of-distribution benchmarks without domain-specific adaptation. These results highlight the potential of recursive harness-tool co-evolution for improving agentic segmentation systems.

%% file: 07_llm_usage.tex
\section*{LLM Usage Statement}

DeepSeek was used to assist with language editing and polishing of the manuscript. Separately, the research method uses \texttt{deepseek-flash} as the segmentation agent and harness editor, as described in the Method and Experiments sections. The authors are responsible for reviewing and verifying all AI-assisted content and take full responsibility for the final manuscript.

%% file: 05_appendix.tex
\raggedbottom

\section{Dataset Details and Evaluation Protocols}
\label{sec:dataset_protocols}

ReasonSeg~\cite{lai2024lisa} uses training, development, and test
splits under the selected-expression protocol. Harness and
tool evolution use only the training split, and system-level selection
uses the development split. Additional evaluation uses ReasonSeg-X~\cite{yun2026starsegmentreasoner},
SGDR~\cite{gao2026reason}, and LensBench~\cite{fu2026xiaomi}, without
benchmark-specific harness selection or fine-tuning.

Medical OOD evaluation uses five frozen Test cohorts: BUSI-Single,
ISIC2016, Kvasir-SEG, CXRMask, and BTCV. Seg-RSI (Base) and Seg-RSI (Final) use
the same configurations as the natural-image comparison, without
medical training or adaptation. Inference inputs contain no
ground-truth points, boxes, or masks. Table~\ref{tab:medical_modalities}
summarizes the imaging modalities and anatomical targets.
Per-task mask IoU follows each benchmark's valid-ground-truth protocol;
cross-benchmark summaries average benchmark-level scores equally
rather than pooling images across datasets.

\begin{table}[ht]
\centering
\caption{\textbf{Medical benchmark modalities and targets.} The five medical OOD benchmarks used in the main evaluation.}
\label{tab:medical_modalities}
\footnotesize
\setlength{\tabcolsep}{3pt}
\renewcommand{\arraystretch}{1.15}
\begin{tabularx}{\columnwidth}{@{}>{\raggedright\arraybackslash}p{0.24\columnwidth}>{\raggedright\arraybackslash}p{0.31\columnwidth}>{\raggedright\arraybackslash}X@{}}
\toprule
\textbf{Benchmark} & \textbf{Modality} & \textbf{Anatomy / target} \\
\midrule
BUSI-Single~\cite{ALDHABYANI2020104863} & Ultrasound & Breast lesions \\
ISIC2016~\cite{gutman2016skinlesionanalysismelanoma} & Dermoscopy (color) & Skin lesions \\
Kvasir-SEG~\cite{jha2019kvasirsegsegmentedpolypdataset} & Endoscopy (color) & Colorectal polyps \\
CXRMask~\cite{jaeger2014two} & Chest radiography (X-ray) & Thoracic structures \\
BTCV~\cite{harrigr_2015} & Abdominal CT & Abdominal organs \\
\bottomrule
\end{tabularx}
\end{table}

\paragraph{Harness-evolution and evolutionary-prompting baselines.}
Self-Harness and RRSI are adapted to segmentation with SAM2.
EVOL-SAM3 uses Qwen2.5-VL with SAM3
and evolves prompts at inference time. Table~\ref{tab:main_results}
reports the complete evaluation results for all three baselines.

\section{Implementation of Interaction Diagnosis}
\label{sec:diagnosis_records}

Interaction diagnoses are persisted as structured records. Each record contains execution
evidence, a mechanism hypothesis, alternative explanations, a proposed
behavioral change, its predicted effect, target cases, anchor cases,
and the investigation result. The editor completes this record in
its analysis phase, then submits an editing plan and an executable
candidate in the subsequent planning and editing phases. The record
and plan remain available in the editor context during revision.
Target and anchor identifiers are restricted to training cases.

The diagnosis guides harness revision; agent-conditioned decoder
training uses the collected spatial prompts and target masks.
Diagnoses, editing plans, and candidate outcomes are retained as
history for later evolution attempts.

The editable harness uses a fixed host interface for VLM inference,
image rendering, SAM2 execution, coordinate conversion, and final
submission. Spatial interventions carry an explicit evidence basis:
parent rollout, public intervention, or annotation-assisted
intervention. Annotation-assisted probes remain offline diagnostic
evidence. The training prompt pool is collected separately from
autonomous agent executions with the retained harness.

\section{Evolution and Selection Protocol}
\label{sec:evolution_protocol}

\paragraph{Data roles and annotation access.}
For the run producing Seg-RSI (Final), both $\mathcal D_H$ and $\mathcal D_T$ use
the same ReasonSeg Train tasks. Harness search uses their execution
records and annotations for investigation; decoder optimization uses
their supervised prompt-mask examples. The ReasonSeg Dev set
supplies version-selection scores and fixed-prompt screening. Test
sets are evaluated after the pair is frozen. The editor's investigation
interface is restricted to Train task identifiers, and candidate
harnesses are checked for embedded training identifiers or GT paths.
At inference, host observations contain the public image and query,
predicted masks, tool quality scores, and execution feedback.

\paragraph{Training pools and optimization settings.}
Each decoder-training stage uses the ReasonSeg training split.
Each stage presents 4,096 GT-box prompts and 4,096 agent prompts. Decoder variants are trained for 1,024 steps with batch size
eight using AdamW, learning rate $10^{-5}$, weight decay 0.01, and
gradient clipping at one. The image and prompt encoders remain frozen.
Each agent episode allows up to four VLM calls and three SAM calls,
with a 2,048-token response limit. Editor budgets and checkpoint
selection are detailed below.

\paragraph{Candidate search and measured selection.}
The main run attempts at most one harness proposal per round over ten
rounds. Each editor phase permits up to 20 turns; investigation permits
12 requests, including up to four training-side harness trials.
Candidate validation probes at most 16 Train cases, prioritizing the
diagnosis targets and anchors. Eligible harnesses receive a full Dev
comparison. Each tool stage saves five decoder candidates at steps
64, 128, 256, 512, and 1,024. Fixed-prompt screening nominates one for
full-agent Dev comparison. Temperature is zero. Selection uses the
recorded score from a complete parent evaluation and a complete
candidate evaluation, accepting only strict gIoU improvement.

\paragraph{Prompt qualification and decoder details.}
The training pool contains prompts from final selected candidates.
For a cropped view, the target mask is cropped to the same rectangle
before deriving the tight GT box and testing Box IoU $\geq0.7$.
Examples without a nonempty target or a qualifying box are excluded
from the agent pool. GT-box prompts use nonempty original targets.
Training alternates GT and agent examples, sampled within each source;
if the qualified agent pool is empty, GT examples supply both sources.
Effective boxes and accumulated signed points are used without
historical mask logits. Image and prompt encoder features are frozen.
For the quality loss, the thresholded-mask IoU targets and the features
entering the quality prediction head are detached; ignored pixels are
excluded from both segmentation and quality targets.

\paragraph{Fixed-prompt checkpoint screening.}
We retain the selected-candidate spatial inputs from the parent
agent's Dev executions. Cases without a selected candidate or a usable
box/positive-point prompt are excluded from replay, consistently across
tool checkpoints. Historical mask priors are omitted. Each checkpoint
selects the highest-quality mask, which is mapped back from its view
to original image coordinates for scoring. The checkpoint with largest
replay gIoU is nominated, with replay cIoU breaking ties. The subsequent
complete-agent comparison uses the full Dev cohort and the fitness
definition in Eq.~\eqref{eq:fitness}.

\paragraph{Experience refresh and investigation targets.}
After component selection, the retained pair executes the full Train
cohort, adding current trajectories, per-task IoU, candidate scores,
and selection regret to the editor's evidence. Historical diagnoses
and revision outcomes are retained. The editor identifies target and
anchor cases from these records, and its replay or intervention
requests consume the stated investigation budget. Refresh and
selection require completed executions. Each round therefore combines a full-cohort
experience refresh with evidence-guided selection of investigation
targets and anchors.

\section{Ablation Protocols}
\label{sec:ablation_protocols}

\paragraph{Independent and staged evolution protocols.}
In Table~\ref{tab:single_component_ablations}, w/o Tool Evolution
corresponds to Harness-only, w/o Harness Evolution to Tool-only,
and Staged Evolution denotes the two-stage setting described below.

Harness-only fixes the original SAM2 tool while evolving the harness.
Tool-only fixes $H_0$ while optimizing the decoder with the same
GT/agent prompt mixture used by Seg-RSI. Staged Evolution
freezes the final Harness-only harness, collects its training prompts
once using the original tool, and optimizes the decoder with the
prompt pool and harness held fixed.
The tool is selected using full-agent Dev gIoU.
The training budgets are matched to the recursive Seg-RSI run.

\paragraph{Agent-only prompt training.}
\label{sec:agent_only_protocol}
The w/o GT-Box Prompts variant retains recursive harness-tool evolution,
ground-truth mask supervision, and the box-overlap threshold $\eta=0.7$,
but draws all tool-training prompts from the qualified agent pool,
without GT-box mixing or fallback. The training budget is matched to
the full configuration. Table~\ref{tab:single_component_ablations}
reports complete evaluations on ReasonSeg, ReasonSeg-X, SGDR, and
LensBench.

\section{Qualitative Case Studies}
\label{sec:qualitative_cases}

\begin{figure*}[t]
\centering
\includegraphics[width=\textwidth]{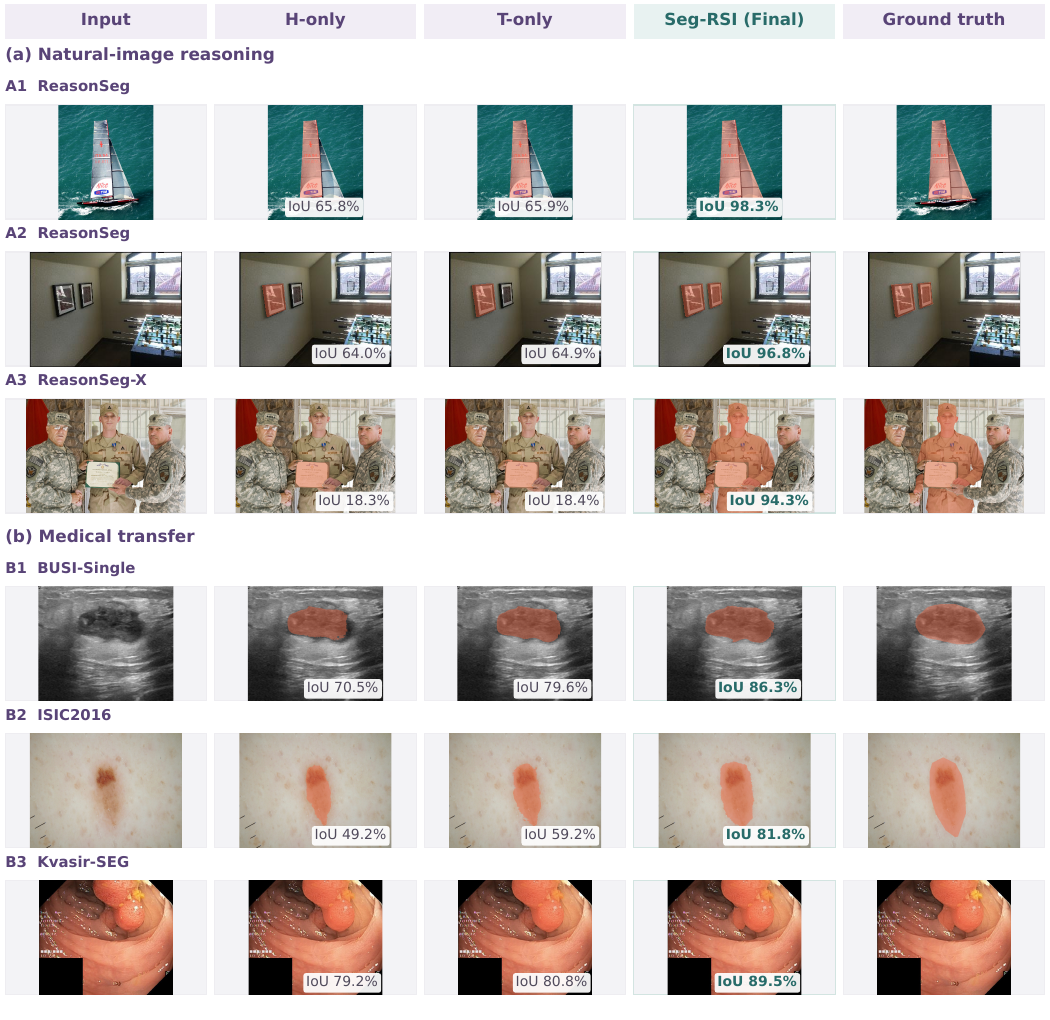}
\caption{\textbf{Qualitative comparison on natural-image and medical benchmarks.}
Input images, Harness-only, Tool-only, and Seg-RSI (Final) predictions,
and ground-truth masks. Orange overlays show predicted foreground
masks with per-case IoU labels. Co-evolving the harness and tool
resolves partial-coverage failures on multi-part reasoning queries
(A1--A3) and sharpens lesion and polyp boundaries under medical OOD
transfer (B1--B3).}
\label{fig:qualitative}
\end{figure*}

Figure~\ref{fig:qualitative} compares test predictions from Harness-only,
Tool-only, and Seg-RSI (Final) across natural-image reasoning and
medical transfer benchmarks, illustrating how harness evolution and
tool evolution reinforce each other.

On multi-part and relational natural-image queries (A1--A3), optimizing
either component in isolation stalls on partial target coverage.
Case~A2 (ReasonSeg, two framed pictures) illustrates this coupling
directly: Tool-only leaves the prompt focused on a single frame
(53.7\% box IoU, 64.9\% mask IoU), whereas Harness-only expands the
bounding box across both frames (90.3\% box IoU) yet its unmodified
SAM2 decoder still segments only one picture (64.0\% mask IoU).
Seg-RSI (Final) pairs complete spatial prompting (95.1\% box IoU) with
an agent-adapted decoder to recover both pictures (96.8\% IoU).
Similarly, in A1 (both sails) and A3 (the certificate together with its
recipient), both single-component arms stop on one sub-target
(65.8\%--65.9\% on A1; 18.3\%--18.4\% on A3), whereas Seg-RSI (Final)
issues revised boxes with positive and negative points and decodes the
full target cleanly (98.3\% and 94.3\% IoU).

On medical OOD cases (B1--B3), Tool-only consistently outperforms
Harness-only across breast ultrasound (79.6\% vs.\ 70.5\%), dermoscopy
(59.2\% vs.\ 49.2\%), and endoscopy (80.8\% vs.\ 79.2\%), showing that
decoder adaptation improves low-contrast lesion and polyp boundaries
without medical training. Co-evolution further improves over Tool-only
on all three cases (86.3\%, 81.8\%, and 89.5\% IoU), including a
22.6~pp gain on B2: cleaner masks from the adapted decoder provide
stronger visual feedback for the evolved harness to refine spatial
prompts and boundary selection.

%% file: main.bbl
\begin{thebibliography}{23}
\providecommand{\natexlab}[1]{#1}
\providecommand{\url}[1]{\texttt{#1}}
\expandafter\ifx\csname urlstyle\endcsname\relax
  \providecommand{\doi}[1]{doi: #1}\else
  \providecommand{\doi}{doi: \begingroup \urlstyle{rm}\Url}\fi

\bibitem[Al-Dhabyani et~al.(2020)Al-Dhabyani, Gomaa, Khaled, and
  Fahmy]{ALDHABYANI2020104863}
Walid Al-Dhabyani, Mohammed Gomaa, Hussien Khaled, and Aly Fahmy.
\newblock Dataset of breast ultrasound images.
\newblock \emph{Data in Brief}, 28:\penalty0 104863, 2020.

\bibitem[{DeepSeek}(2026)]{deepseek-v-4-1-flash}
{DeepSeek}.
\newblock Deepseekv4.1flash, 2026.

\bibitem[Fu et~al.(2026)Fu, Liu, Sun, Wang, Xi, Zhang, Zhang, Jiang, Li, Liu,
  et~al.]{fu2026xiaomi}
Pei Fu, Yike Liu, Yue Sun, Hanmo Wang, Xiuwen Xi, Ruoceng Zhang, Shaojie Zhang,
  Chao Jiang, Hang Li, Bingrui Liu, et~al.
\newblock Xiaomi-lens-0 technical report.
\newblock \emph{arXiv preprint arXiv:2610.23279}, 2026.

\bibitem[Gao et~al.(2026)Gao, Hao, and Yue]{gao2026reason}
Xinyan Gao, Haoran Hao, and Xiangyu Yue.
\newblock Reason twice: Segmentation via candidate discovery and comparative
  reasoning.
\newblock \emph{arXiv preprint arXiv:2606.09303}, 2026.

\bibitem[Gutman et~al.(2016)Gutman, Codella, Celebi, Helba, Marchetti, Mishra,
  and Halpern]{gutman2016skinlesionanalysismelanoma}
David Gutman, Noel C.~F. Codella, Emre Celebi, Brian Helba, Michael Marchetti,
  Nabin Mishra, and Allan Halpern.
\newblock Skin lesion analysis toward melanoma detection: A challenge at the
  international symposium on biomedical imaging (isbi) 2016, hosted by the
  international skin imaging collaboration (isic), 2016.

\bibitem[harrigr(2015)]{harrigr_2015}
harrigr.
\newblock Segmentation outside the cranial vault challenge, 2015.

\bibitem[Jaeger et~al.(2014)Jaeger, Candemir, Antani, W{\'a}ng, Lu, and
  Thoma]{jaeger2014two}
Stefan Jaeger, Sema Candemir, Sameer Antani, Y{\`\i}-Xi{\'a}ng~J W{\'a}ng,
  Pu-Xuan Lu, and George Thoma.
\newblock Two public chest x-ray datasets for computer-aided screening of
  pulmonary diseases.
\newblock \emph{Quantitative imaging in medicine and surgery}, 4\penalty0
  (6):\penalty0 475, 2014.

\bibitem[Jha et~al.(2019)Jha, Smedsrud, Riegler, Halvorsen, de~Lange, Johansen,
  and Johansen]{jha2019kvasirsegsegmentedpolypdataset}
Debesh Jha, Pia~H. Smedsrud, Michael~A. Riegler, Pål Halvorsen, Thomas de
  Lange, Dag Johansen, and Håvard~D. Johansen.
\newblock Kvasir-seg: A segmented polyp dataset, 2019.

\bibitem[Kirillov et~al.(2023)Kirillov, Mintun, Ravi, Mao, Rolland, Gustafson,
  Xiao, Whitehead, Berg, Lo, et~al.]{kirillov2023segment}
Alexander Kirillov, Eric Mintun, Nikhila Ravi, Hanzi Mao, Chloe Rolland, Laura
  Gustafson, Tete Xiao, Spencer Whitehead, Alexander~C Berg, Wan-Yen Lo, et~al.
\newblock Segment anything.
\newblock In \emph{2023 IEEE/CVF international conference on computer vision
  (ICCV)}, pages 3992--4003. IEEE, 2023.

\bibitem[Lai et~al.(2024)Lai, Tian, Chen, Li, Yuan, Liu, and Jia]{lai2024lisa}
Xin Lai, Zhuotao Tian, Yukang Chen, Yanwei Li, Yuhui Yuan, Shu Liu, and Jiaya
  Jia.
\newblock Lisa: Reasoning segmentation via large language model.
\newblock In \emph{2024 IEEE/CVF Conference on Computer Vision and Pattern
  Recognition (CVPR)}, pages 9579--9589. IEEE, 2024.

\bibitem[Liu et~al.(2025{\natexlab{a}})Liu, Peng, Zhong, Yue, Lu, Yu, and
  Jia]{liu2025seg}
Yuqi Liu, Bohao Peng, Zhisheng Zhong, Zihao Yue, Fanbin Lu, Bei Yu, and Jiaya
  Jia.
\newblock Seg-zero: Reasoning-chain guided segmentation via cognitive
  reinforcement.
\newblock \emph{arXiv preprint arXiv:2503.06520}, 2025{\natexlab{a}}.

\bibitem[Liu et~al.(2025{\natexlab{b}})Liu, Qu, Zhong, Peng, Liu, Yu, and
  Jia]{liu2025visionreasoner}
Yuqi Liu, Tianyuan Qu, Zhisheng Zhong, Bohao Peng, Shu Liu, Bei Yu, and Jiaya
  Jia.
\newblock Visionreasoner: Unified visual perception and reasoning via
  reinforcement learning.
\newblock \emph{arXiv e-prints}, pages arXiv--2505, 2025{\natexlab{b}}.

\bibitem[Rasheed et~al.(2024)Rasheed, Maaz, Mullappilly, Shaker, Khan,
  Cholakkal, Anwer, Xing, Yang, and Khan]{rasheed2024glammpixelgroundinglarge}
Hanoona Rasheed, Muhammad Maaz, Sahal~Shaji Mullappilly, Abdelrahman Shaker,
  Salman Khan, Hisham Cholakkal, Rao~M. Anwer, Erix Xing, Ming-Hsuan Yang, and
  Fahad~S. Khan.
\newblock Glamm: Pixel grounding large multimodal model, 2024.

\bibitem[Ravi et~al.(2025)Ravi, Gabeur, Hu, Hu, Ryali, Ma, Khedr, R{\"a}dle,
  Rolland, Gustafson, et~al.]{ravi2025sam}
Nikhila Ravi, Valentin Gabeur, Yuan-Ting Hu, Ronghang Hu, Chaitanya Ryali,
  Tengyu Ma, Haitham Khedr, Roman R{\"a}dle, Chloe Rolland, Laura Gustafson,
  et~al.
\newblock Sam 2: Segment anything in images and videos.
\newblock In \emph{International Conference on Learning Representations}, pages
  28085--28128, 2025.

\bibitem[Ren et~al.(2024)Ren, Huang, Wei, Zhao, Fu, Feng, and
  Jin]{ren2024pixellm}
Zhongwei Ren, Zhicheng Huang, Yunchao Wei, Yao Zhao, Dongmei Fu, Jiashi Feng,
  and Xiaojie Jin.
\newblock Pixellm: Pixel reasoning with large multimodal model.
\newblock In \emph{2024 IEEE/CVF Conference on Computer Vision and Pattern
  Recognition (CVPR)}, pages 26364--26373. IEEE, 2024.

\bibitem[Wei et~al.(2024)Wei, Zhong, Tan, Liu, Zhao, Hu, and
  Yang]{wei2024hyperseg}
Cong Wei, Yujie Zhong, Haoxian Tan, Yong Liu, Zheng Zhao, Jie Hu, and Yujiu
  Yang.
\newblock Hyperseg: Towards universal visual segmentation with large language
  model.
\newblock \emph{arXiv preprint arXiv:2411.17606}, 2024.

\bibitem[Xia et~al.(2026)Xia, Han, Wang, Chen, Zhuang, Lee, Huang, Yu, CuiZhu,
  Ming, et~al.]{xia2026rrsi}
Peng Xia, Rujun Han, Zifeng Wang, Yanfei Chen, Yufan Zhuang, Yoonho Lee,
  Chengsong Huang, Han Yu, Zhongying CuiZhu, Yifei Ming, et~al.
\newblock Rrsi: Regularized recursive self-improvement of agent harnesses.
\newblock \emph{arXiv preprint arXiv:2609.24972}, 2026.

\bibitem[Yang et~al.(2022)Yang, Wang, Tang, Chen, Zhao, and Torr]{yang2022lavt}
Zhao Yang, Jiaqi Wang, Yansong Tang, Kai Chen, Hengshuang Zhao, and Philip~HS
  Torr.
\newblock Lavt: Language-aware vision transformer for referring image
  segmentation.
\newblock In \emph{2022 IEEE/CVF Conference on Computer Vision and Pattern
  Recognition (CVPR)}, pages 18134--18144. IEEE, 2022.

\bibitem[Ye et~al.(2025)Ye, You, Lin, Ji, Dai, and Cao]{ye2025evolving}
Kai Ye, Xiaotong You, Jianghang Lin, Jiayi Ji, Pingyang Dai, and Liujuan Cao.
\newblock Evolving, not training: Zero-shot reasoning segmentation via
  evolutionary prompting.
\newblock \emph{arXiv preprint arXiv:2512.24702}, 2025.

\bibitem[You and Wu(2025)]{you2025seg}
Zuyao You and Zuxuan Wu.
\newblock Seg-r1: Segmentation can be surprisingly simple with reinforcement
  learning.
\newblock \emph{arXiv preprint arXiv:2506.22624}, 2025.

\bibitem[Yun et~al.(2026)Yun, Lee, Bae, Jun, Cho, and
  Ro]{yun2026starsegmentreasoner}
Seokju Yun, Dongheon Lee, Noori Bae, Jaesung Jun, Chanseul Cho, and Youngmin
  Ro.
\newblock Star: Segment anything reasoner, 2026.

\bibitem[Zhang et~al.(2026)Zhang, Zhang, Li, Zhang, Chen, Zhang, Bai, and
  Hu]{zhang2026self}
Hangfan Zhang, Shao Zhang, Kangcong Li, Chen Zhang, Yang Chen, Yiqun Zhang, Lei
  Bai, and Shuyue Hu.
\newblock Self-harness: Harnesses that improve themselves.
\newblock \emph{arXiv preprint arXiv:2606.09498}, 2026.

\bibitem[Zhu et~al.(2026)Zhu, Ouyang, Zhang, Cheng, Hu, Shen, Ran, Chen, Yu,
  Liu, et~al.]{zhu2026lens}
Lianghui Zhu, Bin Ouyang, Yuxuan Zhang, Tianheng Cheng, Rui Hu, Haocheng Shen,
  Longjin Ran, Xiaoxin Chen, Li Yu, Wenyu Liu, et~al.
\newblock Lens: Learning to segment anything with unified reinforced reasoning.
\newblock In \emph{Proceedings of the AAAI Conference on Artificial
  Intelligence}, pages 13952--13960, 2026.

\end{thebibliography}
